\documentclass{article}

\usepackage{arxiv}

\usepackage[utf8]{inputenc} 
\usepackage[T1]{fontenc}    
\usepackage{amsmath,amssymb,amsfonts} 
\usepackage{hyperref}       
\usepackage{url}            
\usepackage{booktabs}       
\usepackage{multirow}       
\usepackage{nicefrac}       
\usepackage{microtype}      
\usepackage{graphicx}
\usepackage{cite}
\graphicspath{ {./images/} }

\title{High-Fidelity Implicit Light Field Representation via Spatial--Angular Structured Encoding and Multi-Resolution Hybrid Features}

\author{
  Yao Guo \quad Ligen Shi \quad Chang Liu\thanks{Corresponding author: \texttt{liuchang@bistu.edu.cn}}\hspace{0.4em}\quad Xiaojuan Deng \quad Di He \quad Jun Qiu \\
  Beijing Information Science and Technology University \\
  Beijing, China
}

\begin{document}
\maketitle

\begin{abstract}
A light field simultaneously captures both the spatial positions and angular directions of light rays in a scene, providing an essential foundation for applications such as free-viewpoint synthesis, digital refocusing, and virtual reality. However, light fields are high-dimensional and exhibit strong spatial--angular coupling. Directly training a multilayer perceptron (MLP) on raw ray coordinates often incurs substantial optimization overhead, whereas employing dense high-resolution 2D feature grids leads to rapid parameter growth. To address these challenges, we propose an implicit light field representation based on spatial--angular structured encoding and multi-resolution hybrid features. Guided by the dominant spatial--angular correlations in a light field, the proposed method constructs a horizontal disparity plane, a spatial texture plane, and a vertical disparity plane to achieve structured encoding of 4D ray coordinates. At each resolution level of every plane, 2D grid features are concatenated along the channel dimension with the element-wise product of 1D line features along the two coordinate axes, forming a plane--line hybrid feature representation. The features across all resolution levels and all three planes are then concatenated sequentially and fed into an implicit color decoder to jointly model multi-scale information and spatial--angular correlations for continuous ray color prediction. While preserving continuous querying capability over the light field, the proposed method effectively reduces reliance on dense high-resolution 2D feature grids. Experimental results on public light field datasets demonstrate that the proposed method achieves an average PSNR of 36.79~dB across three datasets and an average training time of 21~min on INRIA Lytro, striking a favorable trade-off among reconstruction quality, parameter count, training time, and inference time.
\end{abstract}


\section{Introduction}
A light field (LF) simultaneously records the spatial positions and propagation directions of light rays in a scene, providing a fundamental representation for applications such as free-viewpoint synthesis, digital refocusing, 3D perception, virtual reality, and autostereoscopic displays~\cite{levoy1996light,jia2022light}. Compared with a single image, a light field captures multi-view observations of a scene, preserving spatial texture information while encoding view-dependent appearance variations. However, a light field typically consists of a large number of high-resolution sub-aperture views, and its data volume grows rapidly with increasing spatial resolution and angular view count. Directly storing all sub-aperture views preserves the complete observational information but introduces considerable data redundancy, which limits the efficiency of light fields in storage, transmission, and real-time interactive rendering. Existing studies have reduced the storage overhead of light field images through disentangled representation and learned coding~\cite{feng2025lfic}. Nevertheless, such methods primarily focus on compressing and reconstructing discrete multi-view data. By contrast, directly establishing a continuous mapping from ray coordinates to color values offers a new representational paradigm for querying and efficiently reconstructing light fields.

Implicit neural representations (INRs) provide an effective approach for constructing such continuous mappings. Rather than explicitly storing signal values at discrete sampling locations, these methods train a neural network to learn a continuous function from input coordinates to target signals, enabling the prediction of color or other scene attributes at arbitrary query coordinates. NeRF achieves novel view synthesis via a continuous scene function by mapping spatial positions and viewing directions to color and volume density~\cite{mildenhall2020nerf}; SIREN employs periodic activation functions to improve the fitting capability of neural networks for complex signal variations~\cite{sitzmann2020siren}; and Fourier feature mapping projects low-dimensional coordinates into a high-dimensional frequency domain to enhance the capacity of multilayer perceptrons (MLPs) to represent high-frequency functions~\cite{tancik2020fourier}. These studies demonstrate that implicit neural representations offer continuous querying, resolution independence, and flexible functional expressiveness, making them well suited for constructing continuous ray-coordinate-to-color mappings and opening a promising technical pathway for compact light field representations.

Directly fitting a complete light field with a standard MLP still presents notable challenges. Under the two-plane parameterization, a light ray is jointly defined by two angular coordinates and two spatial coordinates. Although a light field is formally a 4D signal, its dimensions are not mutually independent. Projections of the same 3D scene point across different views form straight lines with specific slopes in epipolar plane images (EPIs), where the slopes are directly determined by scene depth~\cite{bolles1987epipolar,wanner2014variational}, reflecting the intrinsic spatial--angular coupling of light fields. If 4D ray coordinates are fed directly into an MLP, the network must simultaneously learn distinct types of variations---including spatial textures, horizontal disparity, and vertical disparity---solely from raw coordinate inputs, which substantially increases the optimization burden. Moreover, texture edges, occluded regions, and view-dependent appearance changes in light fields contain rich high-frequency information. Achieving high-fidelity reconstruction with a conventional network architecture typically requires increasing network depth or width, resulting in larger parameter counts and higher training overhead.

To improve the optimization efficiency of implicit representations, recent studies have incorporated learnable feature encodings into neural field models. Instant-NGP introduces a multiresolution hash encoding that assigns learnable features to spatial locations across multiple scales, accelerating convergence while controlling the storage cost of high-resolution features~\cite{muller2022instant}. TensoRF applies tensor decomposition to factorize high-dimensional radiance fields into multiple low-dimensional factors, thereby compressing model size~\cite{chen2022tensorf}. K-Planes decomposes high-dimensional features onto multiple 2D planes, capturing inter-dimensional correlations through combinations of planar features~\cite{fridovich2023kplanes}. GA-Planes further investigates the combination of tensor-basis features with neural decoders and establishes its connection to low-rank plus low-resolution decomposition in the 2D setting~\cite{sivgin2025gaplanes}. Together, these works lay the groundwork for combining local explicit feature storage with continuous neural decoding. However, when adapting such representations to light fields, feature organization must be tailored to the structural correlations between spatial and angular coordinates. Furthermore, in single-plane feature modeling, the parameter count of a dense 2D grid grows with the product of the resolutions along both axes, whereas relying solely on separable 1D factors restricts the modeling of complex 2D variations. Therefore, organizing feature encodings in accordance with light field geometry to maintain high-fidelity reconstruction quality while controlling parameter overhead remains a critical issue in implicit light field representation.

For neural light field representations, existing research has explored coordinate encoding, ray-space embedding, and geometric modeling. SIGNET adopts a coordinate encoding based on Gegenbauer polynomials combined with periodic activation functions to enhance light field signal fitting~\cite{feng2021signet}; NeuLF models a light field as a continuous function from 4D ray coordinates to color values for novel view synthesis~\cite{li2022neulf}; and Light Field Networks predict ray colors with a single network evaluation, significantly reducing rendering query overhead~\cite{sitzmann2021lfn}. RSEN maps 4D ray coordinates into an interpolatable latent space, improving representation and interpolation performance in ray space~\cite{attal2022rsen}. In addition, RDF combines a radiance representation with a ray displacement field, exploiting light field epipolar geometry and applying local displacement adjustments to handle geometric inconsistencies caused by occlusions for light field reconstruction from sparse, multi-resolution inputs~\cite{liu2026rdf}. Although these methods improve light field representation from the perspectives of input encoding, latent-space mapping, or geometric field modeling, for high-fidelity compact single-scene representation they still lack a mechanism that explicitly embeds dominant spatial--angular correlations into a multi-scale feature encoding structure, and they have not fully balanced the trade-off between high-resolution feature expressiveness and parameter overhead.

To address these issues, we propose an implicit light field representation based on spatial--angular structured encoding and multi-resolution hybrid features. Proceeding from the spatial--angular coupling properties of light fields, the proposed method decomposes 4D ray coordinates into three branches---a horizontal disparity plane, a spatial texture plane, and a vertical disparity plane---and extracts corresponding planar features to realize structured encoding of 4D ray coordinates. At each resolution level within every plane, 2D grid features are concatenated along the channel dimension with the element-wise product of 1D line features along the two coordinate axes, constructing a plane--line hybrid feature representation that balances 2D representational capacity with the parameter cost of high-resolution modeling. Finally, the output features from all resolution levels and all three planes are concatenated and decoded by an MLP-based implicit color decoder to jointly model multi-scale information and cross-plane spatial--angular correlations for continuous ray color prediction. By integrating geometry-guided light field encoding with a multi-resolution plane--line hybrid representation, our method preserves continuous querying capability while effectively reducing dependence on dense high-resolution 2D feature grids, providing compact and efficient feature support for high-fidelity reconstruction of light field structures and fine details.

\section{Method}
\begin{figure}[!htbp]
  \centering
  \includegraphics[width=0.96\textwidth]{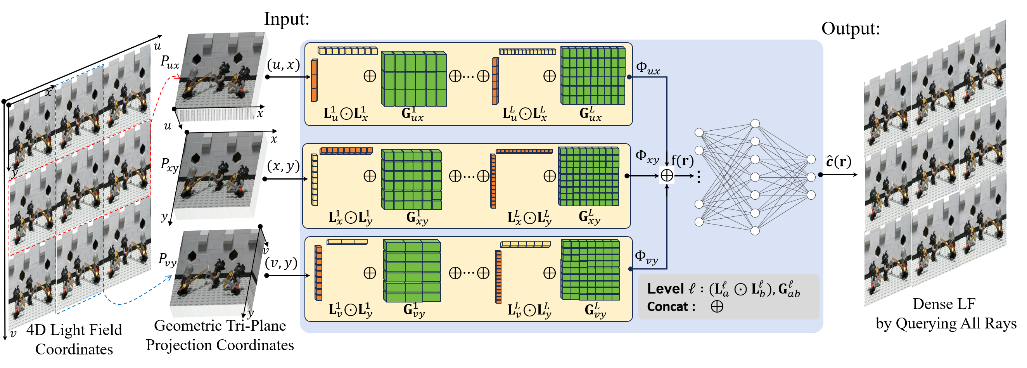}
  \caption{Framework of the implicit light field representation based on spatial--angular structured encoding and multi-resolution hybrid features.}
  \label{fig:framework}
\end{figure}

The overall architecture of the proposed method is illustrated in Fig.~\ref{fig:framework}. Given an input light ray, 2D feature queries are first constructed on the horizontal disparity plane, the spatial texture plane, and the vertical disparity plane according to the spatial--angular correlations of the light field, forming a structured tri-plane encoding. Next, across multiple resolution levels within each plane, 2D grid features and 1D line features along the two coordinate directions are queried separately; the two 1D line features are multiplied element-wise and concatenated along the channel dimension with the 2D grid features to form a plane--line hybrid feature representation. The hybrid features across all resolution levels and planes are then concatenated and passed through a shared implicit color decoder to predict the ray color. Supervised by the ground-truth colors of observed rays, the model jointly optimizes the 2D grids, 1D line features, and decoder parameters.

\subsection{Spatial--Angular Structured Tri-Plane Encoding}
Under the two-plane parameterization, a light ray in a light field is jointly determined by its angular coordinates and spatial coordinates, denoted as
\begin{equation}
  \mathbf{r} = (u, v, x, y),
  \label{eq:ray}
\end{equation}
where $u$ and $v$ denote the horizontal and vertical angular coordinates, and $x$ and $y$ denote the horizontal and vertical spatial coordinates, respectively.

The projected displacement of the same scene point across different views exhibits strong directional correlation in a light field. With the other coordinates held fixed, the relationship between horizontal view variation and horizontal spatial displacement is characterized by a horizontal epipolar plane slice, and an analogous spatial--angular correlation exists in the vertical direction. Meanwhile, textures and edges within a single view are jointly described by the two spatial coordinates. Based on these directional correlations and spatial texture structures, we organize the 4D ray coordinates into three pairs of 2D query coordinates to construct a spatial--angular structured tri-plane encoding:
\begin{equation}
  \mathcal{S} = \{(u, x), (x, y), (v, y)\},
  \label{eq:triplane_coords}
\end{equation}
where the horizontal disparity plane $P_{ux}$ encodes the disparity correlation between horizontal angular view and horizontal spatial position; the spatial texture plane $P_{xy}$ encodes the 2D texture and spatial structure within individual views; and the vertical disparity plane $P_{vy}$ encodes the disparity correlation between vertical angular view and vertical spatial position. Compared with feeding 4D coordinates directly into a single neural network, the tri-plane encoding partitions dedicated feature spaces for distinct coordinate correlations. Taking the horizontal disparity plane as an example, rays sharing the same horizontal angular coordinate $u$ and horizontal spatial coordinate $x$ query the same planar feature location, while their differences along the remaining coordinates are complementarily captured by the other two planes. Consequently, different rays can share common structural features while retaining complementary information from the other coordinate pairs.

Let $\Phi_{ab}(a, b)$ denote the feature function on plane $P_{ab}$. Concatenating the output features of the three planes along the channel dimension yields the structured feature representation of ray $\mathbf{r}$:
\begin{equation}
  \mathbf{f}(\mathbf{r}) = \Phi_{ux}(u, x) \oplus \Phi_{xy}(x, y) \oplus \Phi_{vy}(v, y),
  \label{eq:ray_feat}
\end{equation}
where $\oplus$ denotes channel-wise concatenation. By specifying physically meaningful coordinate pairings, this encoding injects the dominant spatial--angular correlations of the light field into the feature construction process, enabling each plane to focus on its corresponding structural characteristics before joint color prediction by the subsequent decoder.

\subsection{Multi-Resolution Plane--Line Hybrid Feature Representation}
Although the tri-plane encoding decomposes 4D ray feature queries into three 2D coordinate queries, directly employing dense high-resolution 2D grids within each plane still entails substantial parameter overhead, whereas relying solely on combinations of 1D factors struggles to capture complex 2D variations. To balance representational capacity and parameter cost, we construct a multi-resolution plane--line hybrid feature representation within each plane: at a given resolution level, 2D grid features are concatenated along the channel dimension with the element-wise product of 1D line features along the two axes; across levels, sampling resolutions are arranged in a coarse-to-fine hierarchy to achieve multi-scale representation of light field variations.

For any plane $P_{ab}$, we configure $L$ resolution levels. The $\ell$-th level consists of a 2D feature grid $G_{ab}^{\ell}$ together with two 1D line features $L_{a}^{\ell}$ and $L_{b}^{\ell}$ defined along the two coordinate axes. Feature parameters across different planes and resolution levels are learned independently; the subscript $ab$ identifies the plane of each 2D grid, while the plane affiliation of each line feature is determined by its branch in Fig.~\ref{fig:framework}.

Given a query coordinate $(a, b)$, the 2D grid feature is first retrieved via bilinear interpolation:
\begin{equation}
  \mathbf{g}_{ab}^{\ell}(a, b) = \psi_{\mathrm{2D}}(G_{ab}^{\ell}; a, b),
  \label{eq:grid_feat}
\end{equation}
where $\psi_{\mathrm{2D}}$ denotes bilinear interpolation. The 2D feature grid assigns learnable features to coordinate combinations to capture local joint variations of both coordinates, but its parameter count grows with the product of the resolutions along the two axes. Accordingly, we adopt relatively coarse 2D grids to retain 2D local expressiveness while pairing them with 1D line features of higher spatial resolution to supplement high-frequency details.

The 1D line features along the two coordinate directions are obtained via 1D linear interpolation and combined through element-wise multiplication:
\begin{equation}
  \mathbf{q}_{ab}^{\ell}(a, b) = \psi_{\mathrm{1D}}(L_{a}^{\ell}; a) \odot \psi_{\mathrm{1D}}(L_{b}^{\ell}; b),
  \label{eq:line_prod}
\end{equation}
where $\psi_{\mathrm{1D}}$ denotes 1D linear interpolation and $\odot$ denotes element-wise multiplication. For each individual feature channel, the product of the two 1D line features forms a separable function of the two coordinates. At discrete sampling locations, the resulting 2D response matrix for that channel is equivalent to the outer product of two 1D vectors, whose matrix rank is at most~1, yielding a low-rank representation. Combining multiple channels provides diverse separable components that participate jointly with the 2D grid features in color prediction.

Within the same resolution level, the 2D grid feature and the line-feature product are concatenated along the channel dimension:
\begin{equation}
  \mathbf{z}_{ab}^{\ell}(a, b) = \mathbf{q}_{ab}^{\ell}(a, b) \oplus \mathbf{g}_{ab}^{\ell}(a, b).
  \label{eq:hybrid_level}
\end{equation}
This hybrid design preserves the direct representational capacity of 2D grids for joint coordinate variations while introducing parameter-compact high-resolution components, with both feature types jointly supervised by the color reconstruction loss.

Concatenating the outputs across all resolution levels produces the final multi-scale feature of plane $P_{ab}$:
\begin{equation}
  \Phi_{ab}(a, b) = \bigoplus_{\ell=1}^{L} \mathbf{z}_{ab}^{\ell}(a, b).
  \label{eq:multiscale}
\end{equation}
Different resolution levels correspond to different feature sampling intervals. Coarser levels cover broader coordinate ranges using fewer feature nodes, whereas finer levels focus on high-frequency texture edges and delicate local structures. Through cross-level concatenation, the model simultaneously represents multi-scale color, texture, and angular variations, and jointly updates all levels during training.

From a parameter complexity perspective, suppose that at a given level the 2D grid has dimensions $n_a \times n_b$, the two 1D line features have lengths $m_a$ and $m_b$, and each branch has $C$ feature channels. The feature parameter count at this level is then
\begin{equation}
  N_{ab}^{\ell} = C (n_a n_b + m_a + m_b).
  \label{eq:param_count}
\end{equation}
Here, the parameter cost of the 2D grid scales with the grid area, whereas that of the 1D line features scales only linearly with the sum of lengths along the two axes. Thus, compared with relying solely on a single high-resolution dense 2D grid, combining a coarser 2D grid with finer 1D line features reduces the parameter overhead required for high-resolution representation.

\subsection{Multi-Scale Feature Fusion and Implicit Color Decoding}
After obtaining the plane--line hybrid features across all planes and resolution levels, the features of each plane across levels are concatenated via Eq.~\eqref{eq:multiscale} to form its multi-scale representation, and the outputs of the three planes are concatenated along the channel dimension according to Eq.~\eqref{eq:ray_feat} to obtain the complete ray feature $\mathbf{f}(\mathbf{r})$. Subsequently, an MLP-based implicit color decoder maps $\mathbf{f}(\mathbf{r})$ to the corresponding RGB color of the ray:
\begin{equation}
  \hat{\mathbf{c}}(\mathbf{r}) = D_{\theta}(\mathbf{f}(\mathbf{r})),
  \label{eq:decoder}
\end{equation}
where $D_{\theta}$ denotes the color decoder parameterized by $\theta$, and $\hat{\mathbf{c}}(\mathbf{r})$ denotes the predicted ray color. The hidden layers of the decoder employ ReLU activation functions, and the output layer applies a linear mapping to produce three-channel RGB color values.

Feature concatenation retains information from all resolution levels and coordinate pairings, and the MLP decoder jointly models this information via learnable nonlinear transformations so that color prediction leverages both multi-scale features and spatial--angular correlations. Given a mini-batch of ray samples $\mathcal{B}$, we minimize the mean squared reconstruction error between predicted and observed ground-truth colors as the training loss:
\begin{equation}
  \mathcal{L}_{\mathrm{rgb}} = \frac{1}{|\mathcal{B}|} \sum_{(\mathbf{r}_i, \mathbf{c}_i) \in \mathcal{B}} \left\| D_{\theta}(\mathbf{f}(\mathbf{r}_i)) - \mathbf{c}_i \right\|_{2}^{2},
  \label{eq:loss}
\end{equation}
where $\mathbf{c}_i$ is the observed ground-truth RGB value of ray $\mathbf{r}_i$ and $|\mathcal{B}|$ is the number of rays in the batch. During training, rays are randomly sampled from the observed light field and sequentially processed through tri-plane coordinate mapping, multi-resolution feature interpolation, line-feature multiplication, and color decoding, followed by loss computation using Eq.~\eqref{eq:loss}. During backpropagation, interpolation weights propagate gradients to the queried grid nodes, element-wise multiplication propagates gradients to the 1D line features along both axes, and the decoder parameters are updated simultaneously. Consequently, all feature representations and decoder weights are co-optimized toward a unified color reconstruction objective.

\section{Experimental Results and Analysis}
To evaluate the light field representation capability of the proposed method, we conduct experiments on three public light field datasets: EPFL, INRIA Lytro, and Stanford Gantry. We first compare the fitting quality of different methods using quantitative reconstruction metrics and visual comparisons, and analyze representation efficiency in terms of parameter count, training time, and inference time. Finally, we perform ablation studies to examine the effectiveness of the multi-resolution structure, the 2D grid branch, and the 1D line-feature product branch.

\subsection{Experimental Setup}
The experiments select 10 scenes from the EPFL dataset~\cite{rerabek2016epfl}, 5 scenes from the INRIA Lytro dataset~\cite{lependu2018inria}, and 2 scenes from the Stanford Gantry dataset~\cite{vaish2008stanford}, totaling 17 scenes. These scenes span diverse texture complexities, scene occlusions, and view-dependent appearance variations, enabling a comprehensive evaluation of model representation capacity across varied light field structures. All experiments adopt a unified $9 \times 9$ angular view configuration and optimize model parameters independently for each scene.

Baseline methods are configured using the network architectures and default hyperparameters reported in their respective papers and official implementations, and are evaluated under the same hardware environment and angular view settings. Reconstruction quality is assessed using Peak Signal-to-Noise Ratio (PSNR), Structural Similarity Index Measure (SSIM)~\cite{wang2004ssim}, and Learned Perceptual Image Patch Similarity (LPIPS)~\cite{zhang2018lpips}, where higher PSNR and SSIM indicate closer fidelity to the reference images and lower LPIPS indicates smaller perceptual discrepancy. Representation efficiency is evaluated jointly in terms of trainable parameter count, training time, and inference time.

All experiments are conducted on an NVIDIA GeForce RTX 4090 GPU with 24~GB of memory, implemented in Python 3.12 and PyTorch 2.8.0 with CUDA mixed-precision training. Each of the three feature planes in our model uses 8 resolution levels. For the spatial texture plane, the 2D grid resolution increases from $16 \times 16$ to $256 \times 256$; for the two disparity planes, the angular resolution increases from 3 to 9 while the spatial resolution increases from 16 to 128. In the 1D line-feature branch, the spatial resolution ranges from 64 to 512, and the angular direction uses resolution levels matched to the corresponding plane. At each level, the 2D grid branch and the line-feature product branch each output 8-dimensional features, yielding 128-dimensional features per plane after cross-level concatenation and a 384-dimensional ray feature after concatenating all three planes. The implicit color decoder is an MLP with 7 hidden layers of width 256 using ReLU activations, followed by a linear RGB output layer. Each model is trained for 300 epochs. The hidden-layer weight matrices of the decoder are optimized with the Muon optimizer~\cite{jordan2024muon}, while all remaining parameters use the Adam optimizer~\cite{kingma2015adam}, with initial learning rates of 0.02 and 0.01, respectively, dynamically adjusted via a cosine annealing schedule.

\subsection{Comparison of Light Field Reconstruction Results}
Table~\ref{tab:recon_results} presents the quantitative reconstruction results of different methods across the three public datasets. Metrics for each dataset are reported as ``mean $\pm$ standard deviation'' across scenes, and \emph{Average} denotes the equally weighted average of the three dataset means, with its standard deviation computed across the three dataset means. Our method achieves PSNRs of 35.45~dB on EPFL and 37.61~dB on INRIA Lytro, outperforming SIGNET by 1.49~dB and 2.18~dB, respectively, while attaining the lowest LPIPS. Across all three datasets, our method achieves an average PSNR of 36.79~dB and an average LPIPS of 0.02, surpassing all competing methods, while maintaining an average SSIM on par with SIGNET. These results demonstrate that the proposed method effectively balances pixel-level reconstruction accuracy and perceptual visual quality.

\begin{table}[!htbp]
  \caption{Reconstruction results of different methods on public light field datasets.}
  \label{tab:recon_results}
  \centering
  \begin{tabular}{llccc}
    \toprule
    Dataset & Method & PSNR (dB) $\uparrow$ & SSIM $\uparrow$ & LPIPS $\downarrow$ \\
    \midrule
    \multirow{4}{*}{EPFL}
      & SIGNET & $33.96 \pm 2.67$ & $0.93 \pm 0.04$ & $0.09 \pm 0.05$ \\
      & RSEN   & $30.10 \pm 1.64$ & $0.87 \pm 0.05$ & $0.19 \pm 0.06$ \\
      & RDF    & $31.85 \pm 1.73$ & $\mathbf{0.94 \pm 0.02}$ & $0.07 \pm 0.05$ \\
      & Ours   & $\mathbf{35.45 \pm 2.55}$ & $0.93 \pm 0.03$ & $\mathbf{0.02 \pm 0.02}$ \\
    \midrule
    \multirow{4}{*}{INRIA Lytro}
      & SIGNET & $35.43 \pm 3.07$ & $0.91 \pm 0.06$ & $0.12 \pm 0.05$ \\
      & RSEN   & $30.99 \pm 1.81$ & $0.85 \pm 0.09$ & $0.24 \pm 0.07$ \\
      & RDF    & $30.40 \pm 3.63$ & $0.90 \pm 0.04$ & $0.10 \pm 0.05$ \\
      & Ours   & $\mathbf{37.61 \pm 3.61}$ & $\mathbf{0.92 \pm 0.05}$ & $\mathbf{0.04 \pm 0.03}$ \\
    \midrule
    \multirow{4}{*}{Stanford Gantry}
      & SIGNET & $\mathbf{39.37 \pm 2.68}$ & $0.97 \pm 0.02$ & $0.04 \pm 0.01$ \\
      & RSEN   & $36.76 \pm 0.77$ & $0.97 \pm 0.04$ & $0.07 \pm 0.04$ \\
      & RDF    & $29.36 \pm 4.09$ & $0.95 \pm 0.03$ & $0.03 \pm 0.02$ \\
      & Ours   & $37.30 \pm 5.22$ & $\mathbf{0.97 \pm 0.01}$ & $\mathbf{0.01 \pm 0.01}$ \\
    \midrule
    \multirow{4}{*}{Average}
      & SIGNET & $36.25 \pm 2.80$ & $0.94 \pm 0.03$ & $0.08 \pm 0.04$ \\
      & RSEN   & $32.62 \pm 3.62$ & $0.90 \pm 0.06$ & $0.17 \pm 0.09$ \\
      & RDF    & $30.54 \pm 1.25$ & $0.93 \pm 0.03$ & $0.07 \pm 0.04$ \\
      & Ours   & $\mathbf{36.79 \pm 1.17}$ & $\mathbf{0.94 \pm 0.03}$ & $\mathbf{0.02 \pm 0.02}$ \\
    \bottomrule
  \end{tabular}
\end{table}

\begin{figure}[!htbp]
  \centering
  \includegraphics[width=0.92\textwidth]{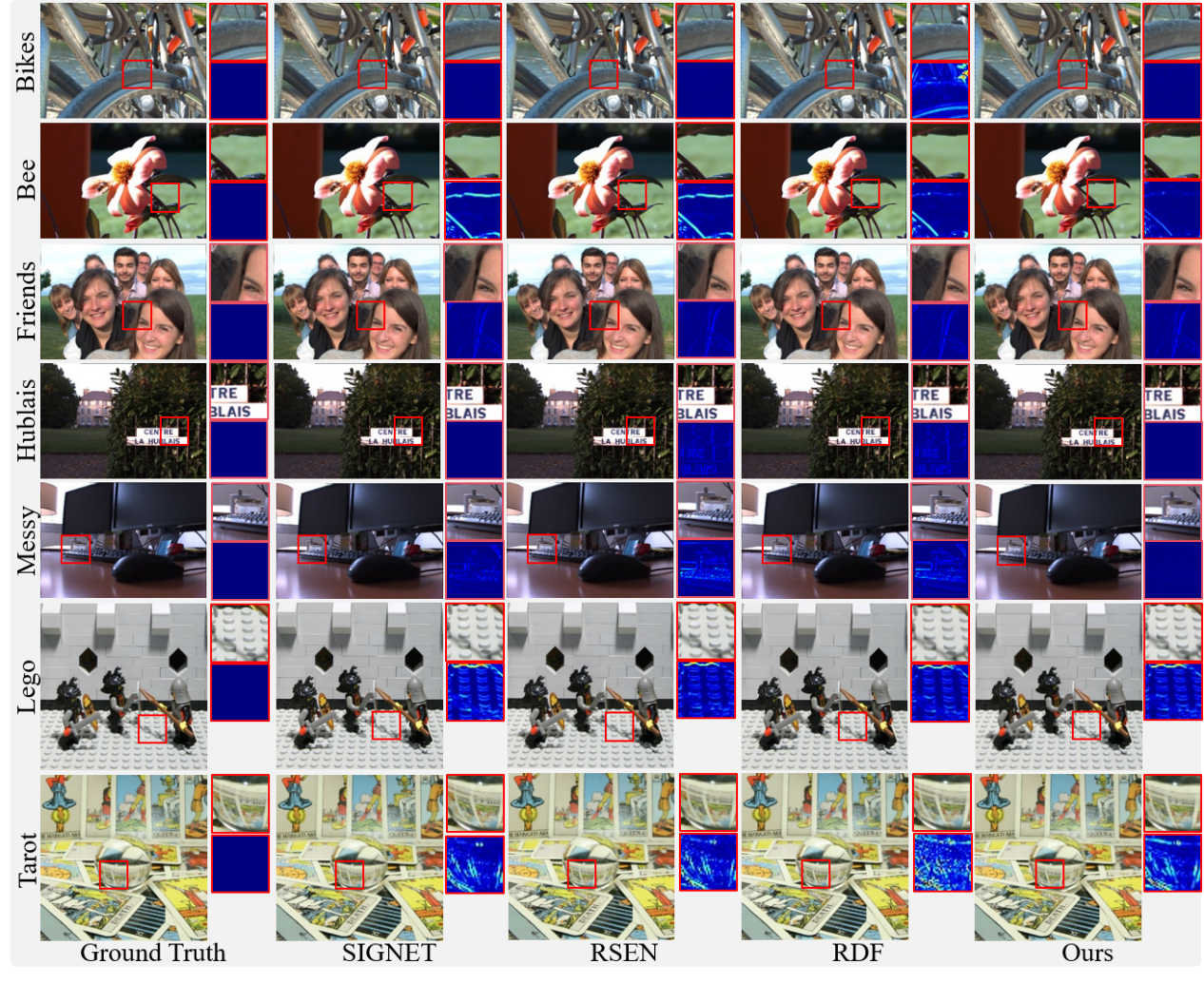}
  \caption{Center-view reconstructions, enlarged regions, and error maps of different methods on representative light field scenes.}
  \label{fig:visual_comp}
\end{figure}

Fig.~\ref{fig:visual_comp} shows center-view reconstructions, enlarged regions, and error maps of different methods on representative light field scenes. Overall, all methods recover the main scene content, with local differences concentrated primarily in fine structures, texture boundaries, and regions with complex appearance. In the \emph{Bee} scene, the error maps of SIGNET and RSEN exhibit pronounced band-like edge residuals, whereas our method produces noticeably milder error responses at the corresponding locations. In the \emph{Hublais} scene, both our method and SIGNET preserve text contours well, showing substantially lower structural text residuals in the error maps than RSEN and RDF. In the \emph{Messy} scene, our method likewise yields smaller local reconstruction errors. These visual comparisons indicate that the proposed method exhibits strong fitting capability in fine structures and object boundary regions.

Nevertheless, limitations remain when dealing with repetitive textures and complex appearances. For instance, in the transparent crystal ball region of the \emph{Tarot} scene, our method still exhibits noticeable reconstruction errors along the internal textures and edges of the sphere. This suggests that while the proposed method improves reconstruction in many local regions, there remains room for further improvement in scenes with dense repetitive textures and complex transparent appearances.

\subsection{Representation Efficiency Analysis}
Beyond reconstruction quality, model size and computational overhead are critical factors for evaluating implicit light field representations. Table~\ref{tab:efficiency} compares the trainable parameter count, average training time, and inference time of different methods on the INRIA Lytro dataset.

\begin{table}[!htbp]
  \caption{Representation efficiency of different methods on the INRIA Lytro dataset.}
  \label{tab:efficiency}
  \centering
  \begin{tabular}{lccc}
    \toprule
    Method & Parameters (M) $\downarrow$ & Training time (min) $\downarrow$ & Inference time (s) $\downarrow$ \\
    \midrule
    SIGNET & 2.37 & 360 & 20 \\
    RSEN   & 1.40 & 180 & 9 \\
    RDF    & \textbf{0.66} & 72 & 12 \\
    Ours   & 1.55 & \textbf{21} & \textbf{8} \\
    \bottomrule
  \end{tabular}
\end{table}

As shown in Table~\ref{tab:efficiency}, our method contains approximately 1.55~M trainable parameters, which is fewer than SIGNET though higher than RSEN and RDF; its main strength lies in the trade-off among reconstruction quality, model size, and optimization efficiency. Combined with Table~\ref{tab:recon_results}, our method uses more parameters than RSEN and RDF on the INRIA Lytro dataset while achieving higher PSNR and shorter training and inference times. Because default training schedules vary across methods, comparing only full training time does not fully reflect convergence efficiency toward comparable reconstruction quality. To address this, Table~\ref{tab:target_psnr} further reports the training time required by each method to reach the same specified target PSNR on the five INRIA Lytro scenes, where all methods share the same target threshold within each scene.

\begin{table}[!htbp]
  \caption{Training time required by different methods to reach the specified PSNR.}
  \label{tab:target_psnr}
  \centering
  \begin{tabular}{lccccc}
    \toprule
    Scene & Target PSNR (dB) & SIGNET (min) & RSEN (min) & RDF (min) & Ours (min) \\
    \midrule
    Bee       & 25.33 & 11   & 29    & 75   & \textbf{0.8} \\
    Building  & 29.93 & 37   & 168   & 70   & \textbf{2.0} \\
    Hublais   & 29.17 & 45   & 155   & 73   & \textbf{1.5} \\
    Messy     & 33.44 & 72   & 173   & 62   & \textbf{2.0} \\
    Sculpture & 32.19 & 60   & 180   & 68   & \textbf{2.0} \\
    \midrule
    Average   & 30.01 & 45.0 & 141.0 & 69.6 & \textbf{1.7} \\
    \bottomrule
  \end{tabular}
\end{table}

The results in Table~\ref{tab:target_psnr} demonstrate that our method reaches the target PSNR in less training time than all competing methods across all five scenes, indicating rapid initial fitting during early optimization. Structurally, tri-plane feature interpolation directly supplies the decoder with local spatial--angular features, while high-resolution 1D line-feature products supplement high-frequency detail components, effectively alleviating the optimization burden of fitting directly from raw coordinates.

\begin{figure}[!htbp]
  \centering
  \includegraphics[width=0.90\textwidth]{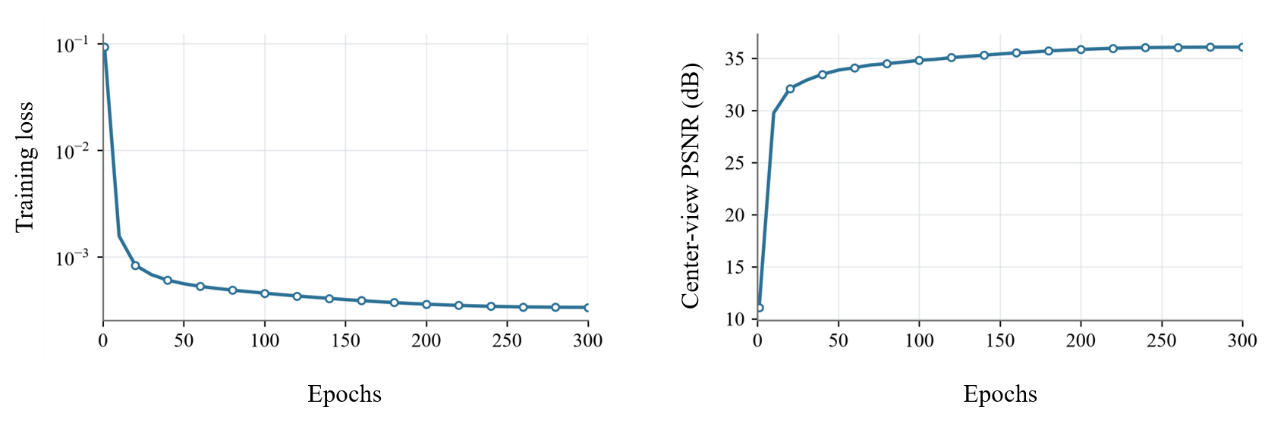}
  \caption{Training curves of the proposed method on the INRIA Lytro dataset. The left and right panels show the training MSE loss and center-view PSNR, respectively.}
  \label{fig:training_curves}
\end{figure}

Fig.~\ref{fig:training_curves} shows the average training curves of our method across the five INRIA Lytro scenes. In the early stage of training, the MSE loss drops rapidly while the center-view PSNR rises correspondingly. As training epochs progress, the rates of loss decrease and PSNR gain gradually diminish, and the curves largely plateau after approximately 250 epochs, exhibiting a smooth transition from fast initial optimization to stable convergence.

\subsection{Ablation Study}
To analyze the contributions of the multi-resolution hierarchy and the two feature branches, we conduct an ablation study on the five scenes of the INRIA Lytro dataset. Using the full model (\emph{Full model}) as the baseline, we individually remove the multi-resolution levels (\emph{w/o multi-res.}), the 1D line-feature product branch (\emph{w/o line prod.}), and the 2D grid branch (\emph{w/o 2D grid}). Quantitative results are reported in Table~\ref{tab:ablation}.

\begin{table}[!htbp]
  \caption{Ablation results of the main components on the INRIA Lytro dataset.}
  \label{tab:ablation}
  \centering
  \begin{tabular}{lccc}
    \toprule
    Configuration & PSNR (dB) $\uparrow$ & SSIM $\uparrow$ & LPIPS $\downarrow$ \\
    \midrule
    w/o multi-res. & $34.67 \pm 3.21$ & $0.90 \pm 0.06$ & $0.05 \pm 0.03$ \\
    w/o line prod. & $35.46 \pm 3.21$ & $0.91 \pm 0.05$ & $0.04 \pm 0.02$ \\
    w/o 2D grid    & $33.60 \pm 3.26$ & $0.87 \pm 0.07$ & $0.09 \pm 0.05$ \\
    Full model     & $37.61 \pm 3.61$ & $0.92 \pm 0.05$ & $0.04 \pm 0.03$ \\
    \bottomrule
  \end{tabular}
\end{table}

As shown in Table~\ref{tab:ablation}, removing any component degrades reconstruction quality. Specifically, removing the multi-resolution structure reduces PSNR by 2.94~dB while degrading both SSIM and LPIPS, demonstrating that multi-scale feature organization helps balance global variations and local detail fitting. Removing the 1D line-feature product branch lowers PSNR by 2.15~dB and slightly reduces SSIM while LPIPS remains unchanged at the reported precision, indicating that high-resolution line-feature products effectively compensate for the detail-representation limitations of coarser 2D grids. Removing the 2D grid branch causes a substantial PSNR drop of 4.01~dB, reduces SSIM to 0.87, and increases LPIPS to 0.09, showing that relying solely on 1D line-feature products is insufficient to match the reconstruction quality of the full model. Overall, under the current configuration, the 2D grids and 1D line-feature products play complementary roles, and combining them with multi-resolution encoding yields superior light field fitting quality.

\begin{figure}[!htbp]
  \centering
  \includegraphics[width=0.90\textwidth]{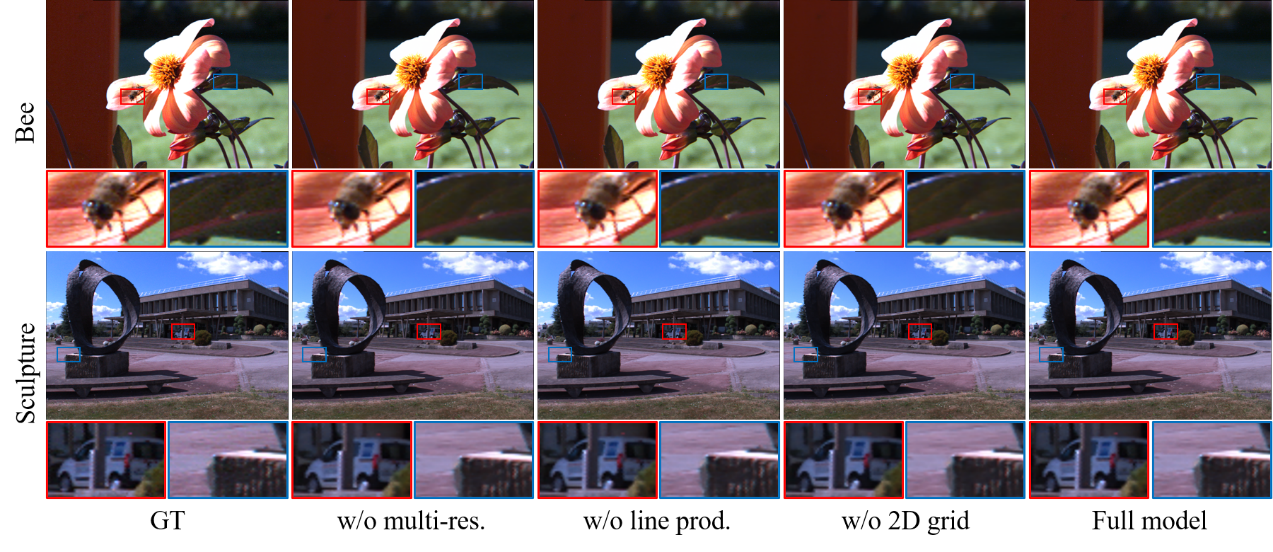}
  \caption{Reconstruction results and enlarged regions under different ablation configurations.}
  \label{fig:ablation_vis}
\end{figure}

Fig.~\ref{fig:ablation_vis} presents visual ablation comparisons and enlarged regions on the \emph{Bee} and \emph{Sculpture} scenes from the INRIA Lytro dataset. In the \emph{Bee} scene, differences among configurations are primarily visible in the preservation of insect contours and fine leaf veins, where ablated variants exhibit blurred boundaries and oversmoothed textures. In the \emph{Sculpture} scene, removing individual modules likewise results in varying degrees of detail loss along the edges of distant vehicles and the vertical textures of foreground objects, whereas the full model restores sharper edges and finer textures more accurately.

To further examine the effect of the multi-resolution hierarchy, we compare configurations with 4, 6, and 8 resolution levels on the two scenes of the Stanford Gantry dataset, with quantitative results summarized in Table~\ref{tab:levels}.

\begin{table}[!htbp]
  \caption{Effect of the number of resolution levels on reconstruction quality and training time.}
  \label{tab:levels}
  \centering
  \begin{tabular}{ccccc}
    \toprule
    Number of levels & PSNR (dB) $\uparrow$ & SSIM $\uparrow$ & LPIPS $\downarrow$ & Training time (min) $\downarrow$ \\
    \midrule
    4 & $36.10 \pm 5.61$ & $0.96 \pm 0.02$ & $0.02 \pm 0.01$ & 13 \\
    6 & $36.91 \pm 5.36$ & $0.96 \pm 0.01$ & $0.02 \pm 0.01$ & 17 \\
    8 & $37.30 \pm 5.22$ & $0.97 \pm 0.01$ & $0.01 \pm 0.01$ & 21 \\
    \bottomrule
  \end{tabular}
\end{table}

As observed in Table~\ref{tab:levels}, increasing the number of resolution levels from 4 to 8 improves PSNR from 36.10~dB to 37.30~dB, slightly raises SSIM, and further reduces LPIPS, while increasing the average training time from 13~min to 21~min. Specifically, the PSNR gains from 4 to 6 levels and from 6 to 8 levels are 0.81~dB and 0.39~dB, respectively, indicating that adding more resolution levels improves fitting quality with diminishing returns.

\begin{figure}[!htbp]
  \centering
  \includegraphics[width=0.90\textwidth]{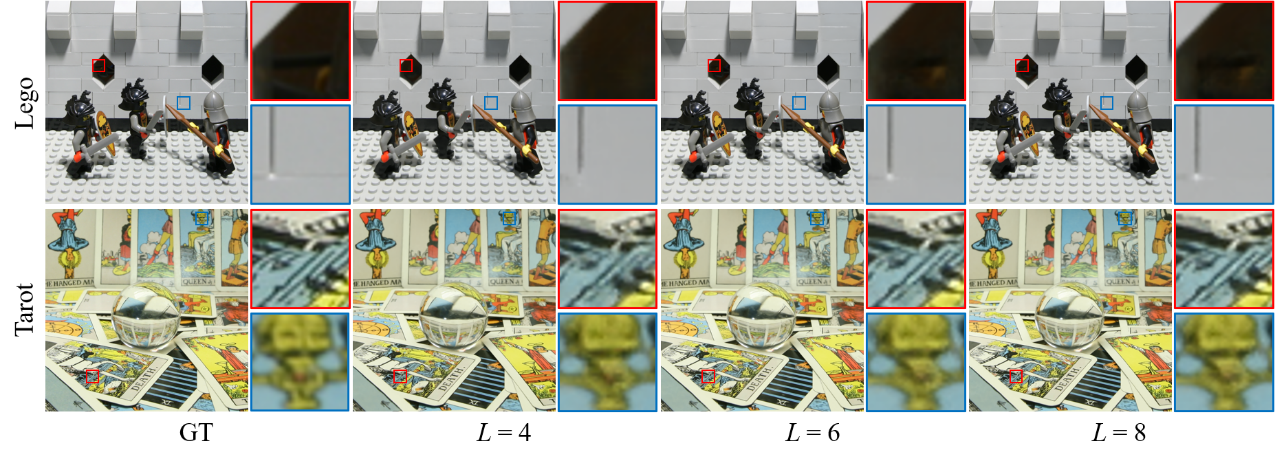}
  \caption{Visual comparison of reconstruction results with different numbers of resolution levels. $L$ denotes the number of resolution levels in the encoding.}
  \label{fig:levels_vis}
\end{figure}

Fig.~\ref{fig:levels_vis} compares reconstruction results and enlarged details under different numbers of resolution levels on the \emph{Lego} and \emph{Tarot} scenes. Compared with the 4-level configuration, the 8-level configuration preserves more fine details along the wall edges in the \emph{Lego} scene and the card lines and pattern regions in the \emph{Tarot} scene, yielding local structures closer to the ground truth. Thus, increasing the number of resolution levels enhances reconstruction quality at the expense of additional training cost. Balancing reconstruction gains against extra training overhead, we adopt 8 resolution levels as the default configuration.

\section{Conclusion}
To address the complexity of modeling spatial--angular correlations and the high parameter overhead of dense high-resolution 2D feature grids in implicit light field representations, we have proposed an implicit light field representation based on spatial--angular structured encoding and multi-resolution hybrid features. Guided by the dominant coordinate correlations of light fields, the method constructs a horizontal disparity plane, a spatial texture plane, and a vertical disparity plane to achieve structured encoding of 4D ray coordinates. At multiple resolution levels within each plane, 2D grid features are combined with the element-wise product of 1D line features to form a plane--line hybrid feature representation, effectively reducing reliance on dense high-resolution 2D grids while preserving 2D representational expressiveness. The multi-resolution features are then concatenated and fed into a shared implicit color decoder to jointly model multi-scale information and cross-plane spatial--angular correlations, establishing a continuous mapping from ray coordinates to color values.

Experimental results on three public datasets---EPFL, INRIA Lytro, and Stanford Gantry---demonstrate that the proposed method achieves a favorable trade-off among reconstruction quality, parameter count, training time, and inference time. In particular, it attains higher PSNR and lower LPIPS on both EPFL and INRIA Lytro, and achieves the lowest LPIPS on Stanford Gantry, although its PSNR on Stanford Gantry remains lower than that of SIGNET. Under the default configuration on INRIA Lytro, the model requires approximately 1.55~M trainable parameters, an average training time of 21~min, and an inference time of 8~s, while converging rapidly to target reconstruction quality. Ablation studies further confirm that, under the current experimental settings, multi-resolution encoding improves light field fitting quality and that 2D grid features and 1D line-feature products provide strong complementary benefits.

Nevertheless, the proposed method still requires per-scene independent optimization, and noticeable reconstruction errors persist on transparent objects, reflective regions, and complex view-dependent appearances. Moreover, the current experiments primarily evaluate the model's fitting capability on observed light fields, whereas its generalization to synthesizing unseen novel views from sparse-view inputs remains to be further verified. Future work will explore feature storage compression and lightweight decoder designs to further reduce model overhead, conduct controlled comparisons across alternative plane combinations and equal parameter budgets to clarify the applicability of spatial--angular structured encoding and multi-resolution hybrid features, and investigate generalization performance in unseen novel view synthesis.

\bibliographystyle{unsrt}
\bibliography{references}

\end{document}